\documentclass[letterpaper, 10 pt, conference]{ieeeconf}  

\IEEEoverridecommandlockouts                              

\usepackage{times}

\usepackage{multicol}
\usepackage{multirow}
\usepackage{hyperref}

\usepackage{amssymb}
\usepackage{amsmath}
\usepackage{textcomp}
\usepackage{graphicx}
\usepackage{dblfloatfix}
\usepackage{cuted}    
\usepackage{capt-of}

\usepackage{booktabs}
\usepackage[table]{xcolor}
\usepackage{placeins}
\usepackage{supertabular}   

\usepackage{pifont}
\usepackage{makecell}
\usepackage{xcolor}

\DeclareRobustCommand{\yesmark}{\textcolor{green!50!black}{\ding{51}}}
\DeclareRobustCommand{\nomark}{\textcolor{red!75!black}{\ding{55}}}

\usepackage{cuted}

\title{\LARGE \bf
Beyond Hitting: Learning Diverse Humanoid \\Badminton Skills with Targeted Return Control
}

\author{Chenhao Liu*, Ningyuan Tian*, Leyun Jiang, Kairan Yao, Jincheng Fu, Yu Zhang, Xiaoyu Ren
    \thanks{*Equal contribution. All authors are with the Phybot Technology Co., Ltd, Guangzhou 510335, China. Email: {\tt\small liuchenhao@phybot.cn}
    }
}

\begin{document}
\maketitle


\begin{strip}
\vspace*{-4.5\baselineskip}
  \centering
  \includegraphics[width=\textwidth]{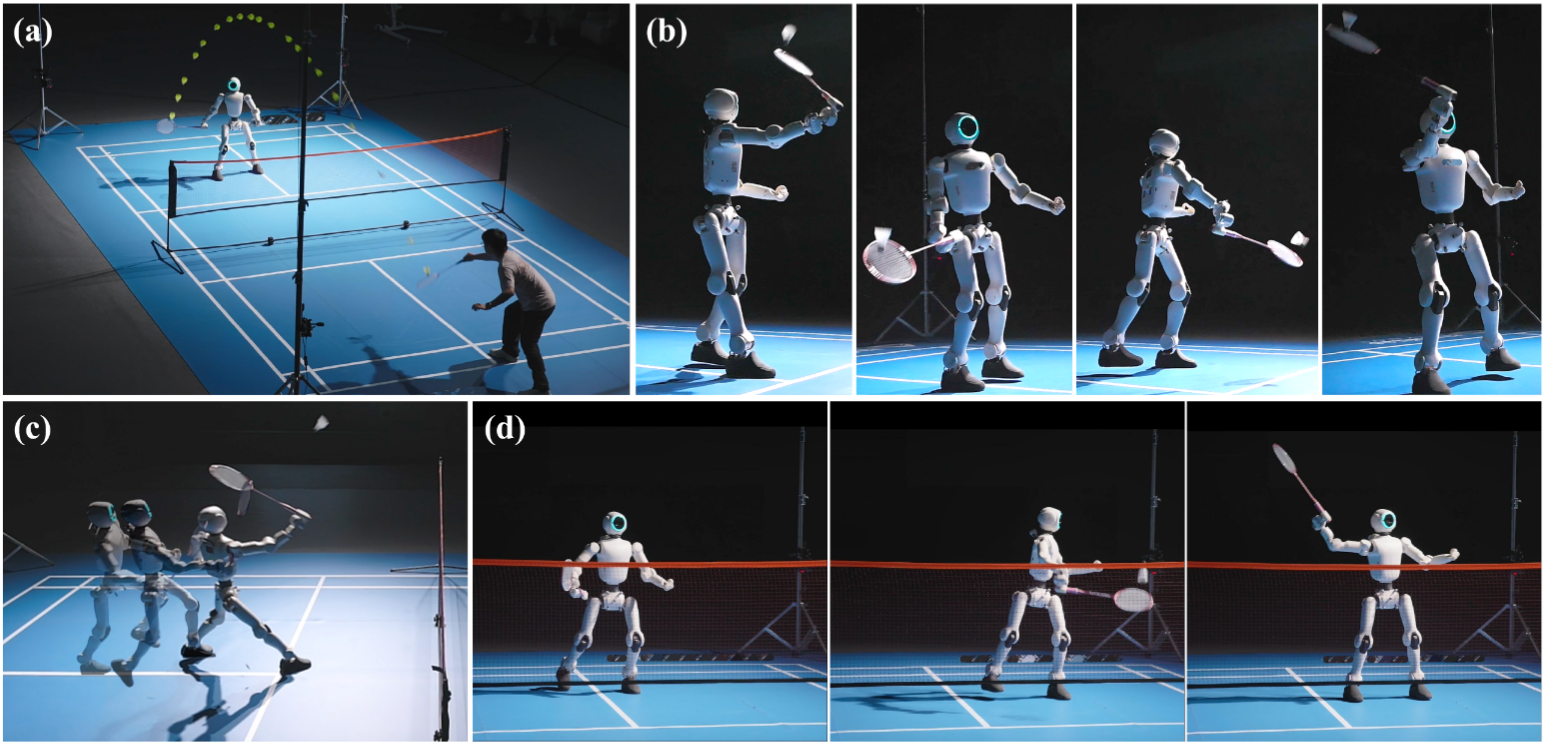}
  \captionof{figure}{\textbf{Beyond Hitting.} Our framework enables a humanoid robot to perform diverse badminton skills with coordinated whole-body control. (a) Sustained human–robot rallies with targeted returns. (b) A diverse repertoire of human-like strokes. (c) Agile lower-body footwork for rapid court coverage. (d) Fluid and coordinated whole-body motion throughout the striking. Project Page: \href{https://beyond-hitting.github.io}{beyond-hitting.github.io}.}
  \label{fig:figure1}
\end{strip}

\begin{abstract}
Humanoid badminton requires more than accurate interception of an incoming shuttle: the humanoid must execute diverse stroke skills from varying interception areas, reposition over a large workspace, and control where the return lands. To address these challenges, we present \textit{Beyond Hitting}, a learning framework for diverse skill acquisition, task-conditioned stroke selection, and targeted return control. Three adversarial motion priors provide soft guidance for overhead, underhand forehand, and underhand backhand strokes, allowing a learned skill selector to choose the most useful stroke from the incoming shuttle state, desired return target, and robot state, replacing rigid hand-crafted skill boundaries. Return placement is incorporated directly into policy training through an annealed curriculum, with the desired landing region provided as an explicit command. The resulting framework learns diverse whole-body badminton skills over an interception workspace of up to 4.4 m by 4.4 m, while the commanded return target jointly guides stroke selection and whole-body return execution. On a real 24-DoF humanoid, the system demonstrates sustained human--robot badminton rallies exceeding 40 hits across several human partners, together with diverse strokes, agile footwork, and coordinated whole-body motion.
\end{abstract}

\section{Introduction}

Humanoid robots have made rapid progress in locomotion and whole-body control \cite{gu2026humanoid}, yet fast interaction with moving objects remains challenging. Racket sports require rapid perception, precise interception, and coordinated whole-body motion under tight timing constraints. Badminton further adds nonlinear shuttlecock aerodynamics, brief racket--shuttle contact windows, and large-amplitude swings that must be coordinated with agile footwork and balance. In our setting, reaction time is typically below $0.7$ s, while feasible interceptions span roughly $4 \mathrm{m}\times4 \mathrm{m}$, demanding accurate racket control and large-scale whole-body repositioning.

Playing badminton is also fundamentally different from merely hitting a shuttlecock. Human players use overhead, underhand, forehand, and backhand strokes for interceptions at different heights and lateral positions. Stroke and return are inherently many-to-many: different strokes can handle similar incoming shuttles, while the same stroke can send shuttles to different landing locations. Stroke diversity should therefore serve task conditions, expanding the reachable workspace and supporting longer rallies. Return control must likewise go beyond successful contact toward adjustable placement over intended court regions. Existing legged badminton systems do not yet combine these capabilities \cite{scirobotics.adu3922,liu2025humanoid,chen2026learning}. To bridge this gap, we develop a learning framework that integrates diverse stroke skill learning, task-conditioned skill selection, and target-guided return control to enable sustained multi-ball humanoid badminton rallies.

For \textbf{diverse stroke skill learning}, we use three skill-specific adversarial motion priors to guide overhead, underhand-forehand, and underhand-backhand styles over overlapping interception supports. This expands the task-space coverage and allows multiple strokes to handle similar incoming shuttles. With only 2 min 44 s of reference motion, the policy learns three badminton skills while covering an interception area of up to 4.4 m by 4.4 m.

For \textbf{task-conditioned skill selection}, a learned skill selector uses the incoming shuttle state, desired return target, and robot state to choose among feasible strokes rather than relying on fixed geometric boundaries. 

Then, we introduce \textbf{target-guided whole-body return learning}. The desired landing region directly conditions the whole-body policy, allowing each selected stroke to adapt its racket motion and whole-body coordination toward the same return target that guides skill selection. Through the annealed curriculum \cite{liu2025humanoid}, optimization progressively shifts from reliable interception and striking toward return placement.

As a result, the combination of these components enables \textbf{sustained multi-ball real-world humanoid badminton}. The resulting system executes three complementary stroke families and sustains human--robot rallies exceeding 40 hits. To our knowledge, this is the first humanoid badminton system to demonstrate sustained multi-ball human--robot rallies at this scale. We validate the proposed approach through extensive simulation and hardware experiments.

\section{Related Work}

\subsection{Motion Priors in Robotic Sports}

Motion priors are widely used in dynamic humanoid tasks to guide exploration and encourage structured behaviors. Adversarial approaches such as AMP and ASE impose distribution-level motion objectives without requiring frame-wise tracking \cite{peng2021amp,peng2022ase}, whereas tracking-based methods provide stronger reference-trajectory supervision \cite{peng2018deepmimic,truong2025beyondmimic,wang2026omnixtreme,wang2026humanx}. In robotic sports, these priors help avoid stereotyped motions that may arise from purely task-driven reinforcement learning \cite{liu2025humanoid,hu2025pace}. A key challenge is how motion priors scale with task-space coverage. Reference-efficient methods such as HITTER\cite{su2025hitter} and RoboNaldo\cite{zhong2026robonaldo}, as well as systems for skateboarding\cite{han2026husky}, and reactive soccer\cite{wang2025learning}, rely on relatively narrow motion families and can therefore be supported by limited reference data. In contrast, broader skill diversity is often obtained by expanding the reference representation. Several recent systems take this route. Human-like humanoid badminton \cite{chen2026learning} uses tracking, distillation, AMP, and interaction refinement; SMASH \cite{ren2026smash} constructs a denser workspace-covering strike library with a Motion-VAE; and humanoid tennis\cite{zhang2026learning} learns a latent action space from a large collection of human motion fragments. These approaches improve task--motion coverage but increase dependence on motion-data acquisition, generation, filtering or distillation quality. An alternative way to expand a single reference representation is to use multi-motion priors, each capturing a distinct motion family. Humanoid goalkeeping \cite{ren2025humanoid}, for example, assigns different priors according to manually defined spatial regions. Such a method is effective when skills cover clearly separated regions, but is less suitable when several skills are feasible for the same task. Our method instead uses independent AMP discriminators as style priors over overlapping predefined training supports while learning task-conditioned skill selection from interaction outcomes. This separates \emph{style} coverage from \emph{task-space} coverage, allowing a small reference dataset to guide multiple stroke families without requiring demonstrations to densely cover the full interception workspace or hand-crafted skill boundaries.

\subsection{Humanoid Racket Sports}

Recent humanoid racket-sport systems have demonstrated dynamic whole-body striking. HITTER, SMASH, and PACE achieve fast and consecutive table-tennis interactions on humanoid platforms \cite{su2025hitter,ren2026smash,hu2025pace}. However, table-scale sports require substantially less whole-body repositioning than badminton. Existing robotic badminton systems either operate on non-humanoid platforms \cite{scirobotics.adu3922,wang2025integrating} or remain limited in interception coverage and sustained human--robot rallies \cite{liu2025humanoid,chen2026learning}. Expanding the functional interception workspace is therefore particularly important for long-horizon humanoid badminton. Return placement is another limitation across racket-sport systems. Some badminton frameworks focus primarily on successful shuttle hitting without explicitly modeling landing control \cite{scirobotics.adu3922,liu2025humanoid}. HITTER and SMASH instead use hierarchical model-based planners to convert desired return outcomes into desired racket striking states \cite{su2025hitter,ren2026smash}. Other approaches incorporate landing-related objectives during policy learning \cite{chen2026learning,zhang2026learning,hu2025pace}. Our method instead uses an explicitly commanded landing region to guide both stroke execution and skill selection. This links within-skill adaptation to selection across complementary skills.

\section{System Overview}

\begin{figure*}[!t]
  \centering
  \includegraphics[width=\textwidth,height=0.37\textheight]{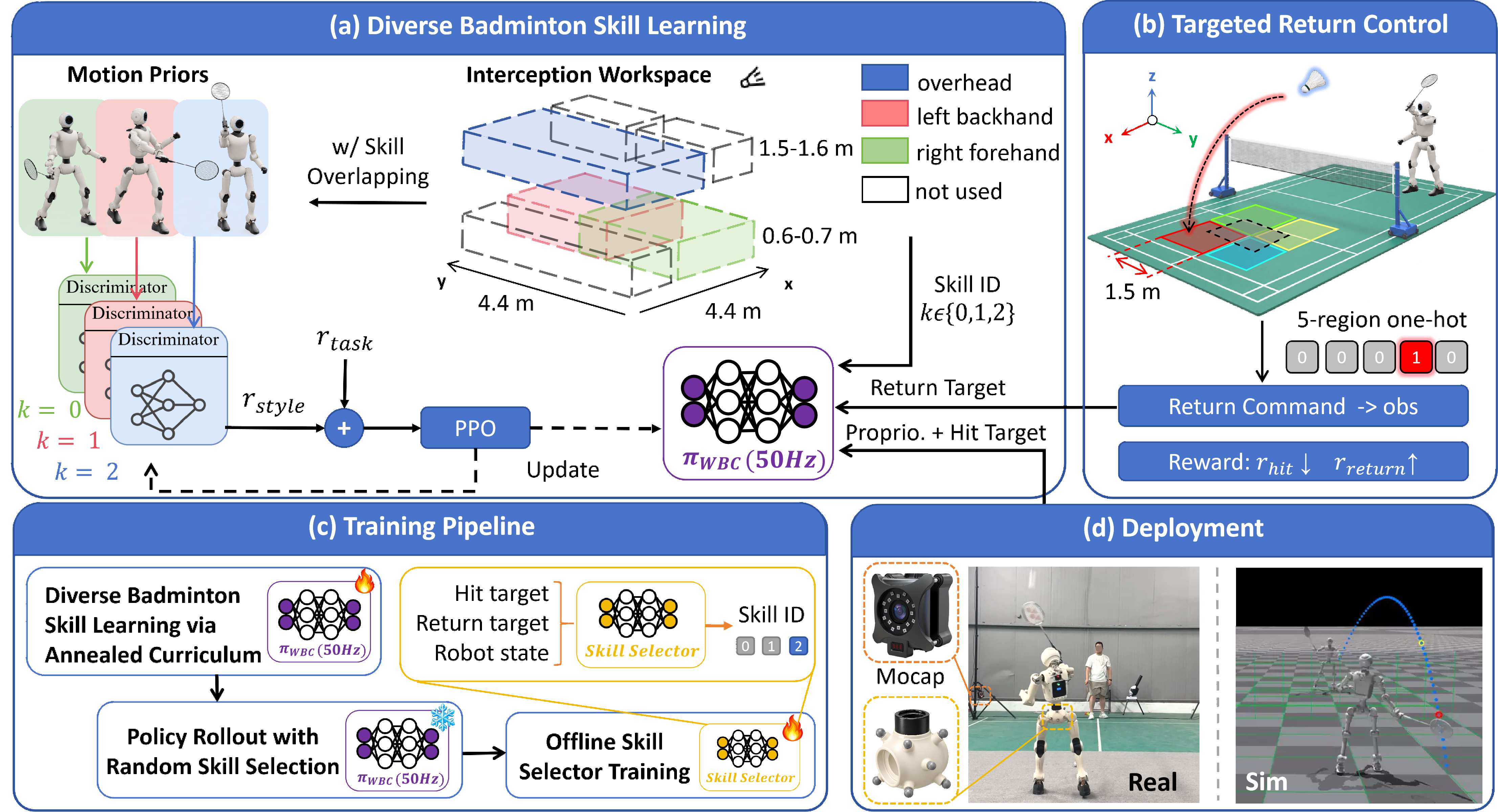}
  \caption{\textbf{System overview.}
(a) \textbf{Diverse badminton skill learning.} Three motion-prior datasets provide style guidance for overhead, underhand-forehand, and underhand-backhand strokes through independent AMP discriminators, while PPO trains a unified whole-body controller over overlapping interception regions.
(b) \textbf{Targeted return control.} A desired landing region is provided as a return command, while the hitting reward is annealed in this training stage and the return reward is strengthened to learn controllable shuttle placement.
(c) \textbf{Training pipeline.} The whole-body policy is first trained with an annealed curriculum and position-conditioned skill usage; rollout data are then used to train the task-conditioned skill selector, which predicts the most suitable skill for each incoming shuttle.
(d) \textbf{Deployment.} The trained system is deployed on the real humanoid using motion-capture sensing and evaluated in both real-world and simulation badminton scenarios.}
  \label{fig:system_overview}
\end{figure*}

Our system consists of two learned modules: a \emph{multi-skill whole-body policy} and a \emph{task-conditioned skill selector}, as illustrated in Fig.~\ref{fig:system_overview}. The whole-body policy is trained with an annealed curriculum \cite{liu2025humanoid}, progressing from locomotion and shuttle striking to targeted return control. Three skill-specific AMP discriminators provide motion-style priors with overlapping interception regions. During deployment, an EKF estimates the shuttle state and predicts its trajectory, from which candidate interception targets are generated within predefined high and low hitting bands. The selector chooses a skill once for each incoming shuttle, and the selected skill ID is held fixed throughout the stroke and passed to the whole-body policy. We evaluate the system on a $1.35\mathrm{m}$ tall, 24-DoF humanoid platform with a 7-DoF arm and a standard full-size badminton racket. Experiments are conducted on an $8\mathrm{m}\times5\mathrm{m}$ court equipped with eight motion-capture cameras for robot and shuttle tracking.

\section{Method}
\subsection{Multi-Skill Whole-Body Policy Learning}
We formulate whole-body badminton control as a partially observable Markov decision process (POMDP)
$\mathcal{M}=(\mathcal{S},\mathcal{O},\mathcal{A},P,R,\gamma)$,
where $s_t\in\mathcal{S}$ denotes the underlying state, $o_t\in\mathcal{O}$ the policy observation, $a_t\in\mathcal{A}$ the action, $P(s_{t+1}\mid s_t,a_t)$ the transition dynamics, $r_t = R(s_t,a_t)$ the reward, and $\gamma$ the discount factor. We optimize a stochastic policy $\pi_\theta(a_t\mid o_t)$ to maximize $J(\theta)=\mathbb{E}_{\pi_\theta}\left[\sum_{t=0}^{T-1}\gamma^t r_t\right].$ The policy is trained using PPO \cite{schulman2017proximal} with an asymmetric actor--critic architecture. The actor observation contains a 104-D current observation together with ten history frames. In addition to proprioceptive states, it includes external task information such as the predicted shuttle interception state, skill ID, and return-target command. The critic receives a 116-D privileged observation containing noise-free current states, racket velocity, and preemptive variables required to make value estimation better posed \cite{scirobotics.adu3922}. The policy outputs desired positions for all 24 actuated joints, which are tracked by a joint-space PD controller at 500~Hz.

The reward consists of task and style objectives,
$r_t = w_{\mathrm{task}}r_{\mathrm{task}} + w_{\mathrm{style}}r_{\mathrm{style}}$. The task objective is progressively modified by an annealed curriculum, while $r_{\mathrm{style}}$ encourages distinct human-like badminton motions. Importantly, motion diversity is not merely for visual variation: different stroke families provide complementary interception capabilities and directly affect task-space coverage and return performance.

\paragraph{Position-conditioned multi-AMP guidance}
We employ three independent AMP discriminators for overhead (OH), underhand-forehand (FH), and underhand-backhand (BH) strokes. Their training supports are set to overlap in the interception workspace, as illustrated in Fig.~\ref{fig:system_overview}(a):
\begin{align}
    \mathcal{R}_{\mathrm{FH}}
    &= [-1.5,2.2]\times[-0.5,2.2]\times[0.6,0.7], \\
    \mathcal{R}_{\mathrm{BH}}
    &= [-1.5,2.2]\times[-2.2,0.5]\times[0.6,0.7], \\
    \mathcal{R}_{\mathrm{OH}}
    &= [-2.2,1.5]\times[-2.2,2.2]\times[1.5,1.6],
\end{align}
where coordinates are expressed in the task frame in meters. The forehand and backhand supports overlap laterally over
$y\in[-0.5,0.5]$, while the horizontal projections of the overhead and underhand supports $x\in[-1.5,1.5]$ overlap. These regions define the training support of each skill rather than hard deployment-time decision boundaries, allowing several skills to remain feasible under similar task conditions.

We retarget $2$ min $44$ s of human badminton motion to the humanoid, with each skill dataset containing both slow short-step and fast large-step strikes. Each discriminator observes a ten-frame proprioceptive history without shuttle or task information. The resulting style reward therefore focuses on motion characteristics rather than encoding task-space coverage. For each skill $k\in\{0,1,2\}$, we train an independent discriminator using the standard least-squares AMP objective \cite{peng2021amp}. The active discriminator provides the style reward $r_{\mathrm{style}}$.

\paragraph{Annealed task curriculum}
Following \cite{liu2025humanoid}, task learning proceeds from locomotion to striking and finally to return control. In the first stage, $r_{\mathrm{task}}$ is dominated by a locomotion objective $r_{\mathrm{loco}}$, encouraging the robot to reach interception targets over a large workspace. In the second stage, the locomotion weight is reduced and a sparse hitting reward $r_{\mathrm{hit}}$ is introduced. This reward is evaluated only at the designated impact time based on racket position, orientation, and swing velocity. Each episode contains six striking events.

We pre-generate about 50,000 shuttle trajectories using the aerodynamic model \cite{cohen2015physics} and extract one high and one low candidate interception point from each trajectory. The target racket-face normal is set opposite to the incoming shuttle velocity. In overlapping regions, multiple feasible skills can be sampled during policy training, exposing the controller to alternative stroke choices for the learned selector.

After the first two stages, the policy can reliably intercept shuttles over the prescribed workspace. However, because the required racket normal is strongly coupled to the incoming trajectory and the swing velocity remains unconstrained, successful contact alone does not guarantee a good return: the shuttle may still hit the net or land outside the desired region. This motivates the final targeted-return stage.

\subsection{Targeted Return Control}

The third curriculum stage explicitly incorporates landing placement into whole-body policy learning. We reduce the striking weight and introduce the return objective,
$r_{\mathrm{task}}^{(3)}=\alpha_{\mathrm{hit}}r_{\mathrm{hit}}+\alpha_{\mathrm{return}}r_{\mathrm{return}}$, with
$\alpha_{\mathrm{hit}}\downarrow$ and $\alpha_{\mathrm{return}}\uparrow$.
This relaxes the nominal racket-pose constraint, allowing the policy to deviate from the incoming-velocity-aligned pose when beneficial for return placement.

The return command is represented by a five-dimensional one-hot vector corresponding to the target regions in Fig.~\ref{fig:system_overview}(b). Four $1.5\,\mathrm{m}\times1.5\,\mathrm{m}$ regions cover
\begin{align}
    \mathcal{T}_1 &: x\in[3.5,5.0],\; y\in[0,1.5],  \;\;\;\; \mathbf{z}_1=[1,0,0,0,0],\\
    \mathcal{T}_2 &: x\in[5.0,6.5],\; y\in[0,1.5],  \;\;\;\; \mathbf{z}_2=[0,1,0,0,0],\\
    \mathcal{T}_3 &: x\in[3.5,5.0],\; y\in[-1.5,0], \; \mathbf{z}_3=[0,0,1,0,0],\\
    \mathcal{T}_4 &: x\in[5.0,6.5],\; y\in[-1.5,0], \; \mathbf{z}_4=[0,0,0,1,0],
\end{align}
and an additional central region is
\begin{equation}
    \mathcal{T}_5:
    x\in[4.25,5.75],\;
    |y| \le 0.75, \; \mathbf{z}_5=[0,0,0,0,1],
\end{equation} where $\mathbf{z}$ is the corresponding one-hot command.
During the first two curriculum stages this command is filled with zeros, so it does not affect policy learning. No additional landing-state observation is required: after receiving the desired region, the policy relies on shuttle state observation and proprioception to adjust racket motion.

At the designated impact time, a strike is considered valid when the racket position and orientation errors satisfy
\begin{equation}
    e_p < 0.2~\mathrm{m},
    \qquad
    e_R < 0.5~\mathrm{rad}.
    \label{eq:H-SR}
\end{equation}
The relatively loose orientation threshold intentionally leaves room for the policy to change the racket normal for return control. For a valid strike, we compute the post-impact shuttle velocity using an elastic collision approximation\cite{scirobotics.adu3922}: 
\begin{equation}
    \mathbf{v}_{\mathrm{out}}
    =
    \mathbf{v}_{\mathrm{in}}
    -
    2
    \left[
        (\mathbf{v}_{\mathrm{in}}
        -\mathbf{v}_{\mathrm{racket}})
        ^\top\mathbf{n}
    \right]\mathbf{n},
    \label{eq:shuttle_impact}
\end{equation}
where $\mathbf{v}_{\mathrm{in}}$ is the incoming shuttle velocity,
$\mathbf{v}_{\mathrm{racket}}$ is the racket linear velocity at impact,
and $\mathbf{n}$ is the racket-face normal expressed in the world frame.
The post-impact trajectory is then integrated using the shuttle aerodynamics until it reaches the ground. Denoting the resulting landing point by $\mathbf{p}_{\mathrm{land}}$, we evaluate its distance from the commanded rectangular target. Let $\mathbf{c}_j\in\mathbb{R}^2$ be the center of target region $j$,
$\mathbf{h}$ its half-size, and
$\mathbf{p}^{xy}_{\mathrm{land}}$ the horizontal landing position.
The component-wise distance outside the target rectangle is
\begin{equation}
    d_{\mathrm{out}}
    =
    \left\|
    \max\left(
        \left|\mathbf{p}^{xy}_{\mathrm{land}}-\mathbf{c}_j\right|
        -\mathbf{h},
        \mathbf{0}
    \right)
    \right\|_2.
\end{equation}
The return reward is
\begin{equation}
    r_{\mathrm{return}}
    =
    \mathbb{I}_{\mathrm{hit}}\,
    \operatorname{clip}
    \left(
        1-d_{\mathrm{out}},\,0,\,1
    \right),
    \label{eq:return_reward}
\end{equation}
where $\mathbb{I}_{\mathrm{hit}}$ indicates a valid strike. Thus,
$r_{\mathrm{return}}=1$ for any landing point inside the commanded region and decreases linearly with distance outside the region. Similar to $r_{\mathrm{hit}}$, this reward is activated only once at the striking event. Embedding the differentiating task signal in RL training allows racket velocity and orientation to adapt jointly with whole-body motion, rather than requiring a separate planner to explicitly compute the desired striking state.

\subsection{Task-Conditioned Skill Selector}

The multi-skill policy above provides a repertoire of feasible badminton strokes, but does not determine which stroke should be used for a particular return. Because the feasible skill regions overlap, fixed geometric boundaries can underutilize alternative feasible strokes and often yield suboptimal task performance. We therefore learn a task-conditioned selector from interaction utility rather than prescribing the skill boundaries.

We learn a skill-value function from policy rollouts. For each incoming shuttle, we evaluate overhead skill at the high interception target and both underhand skills at the low target under the same randomly sampled return command. Each episode contains two incoming shuttle trajectories, yielding six skill-conditioned striking trials.

We collect approximately $50{,}000$ episodes in simulation, corresponding to roughly $300{,}000$ skill-conditioned strikes. Only $26.5\%$ of the trials fail to make valid contact, indicating substantial overlap in the set of skills that can successfully interact with a given task context. Each sample is represented by $(\mathbf{x},k,R)$, where $\mathbf{x}\in\mathbb{R}^{21}$ is the task context containing the two candidate interception poses, desired return target, and robot-base state; $k\in\{0,1,2\}$ is the skill ID; and the utility target is $R=r_{\mathrm{hit}}\,r_{\mathrm{return}}$. The multiplicative form assigns high utility only to skills that both execute a precise strike and produce a useful landing outcome.

We model the conditional expected task utility as $Q(\mathbf{x},k)=\mathbb{E}\left[R\mid\mathbf{x},k\right]$. Because only three discrete skills are available, a shared three-hidden-layer MLP $Q_\phi:\mathbb{R}^{21}\rightarrow\mathbb{R}^3$ predicts the utility of all skills simultaneously.
It is trained using mean-squared error over the rollout dataset,
\begin{equation}
    \mathcal{L}_{Q}
    =
    \frac{1}{N}
    \sum_{i=1}^{N}
    \left(
        Q_\phi(\mathbf{x}_i,k_i)-R_i
    \right)^2.
\end{equation}
The learned value model achieves a test MAE of $0.093$, corresponding to an average prediction error of approximately $9.3\%$ of the normalized task-utility range.

At deployment, the selector chooses
\begin{equation}
    k^\star
    =
    \arg\max_{k\in\{0,1,2\}}
    Q_\phi(\mathbf{x},k).
    \label{eq:skill_selection}
\end{equation}
The selector is queried only once when a new incoming shuttle is observed, and the selected skill ID is held fixed to prevent skill switching during the swing. 

\section{Experiments}
We evaluate our method through three sets of experiments. The first two are conducted in simulation, while the last in the real world. First, we provide a high-level comparison with existing methods in terms of capabilities and quantitatively evaluate the performance of our method. Second, we carry out ablation studies to quantify the contributions of our main components. Finally, we deploy the trained policy on real robots to evaluate its real-world performance.

\subsection{Comparison with Existing Methods}

\paragraph{High-level comparison}
We select \textbf{annealed curriculum} \cite{liu2025humanoid}, \textbf{Imitation-to-Interaction} \cite{chen2026learning}, and \textbf{legged manipulators} \cite{scirobotics.adu3922} as baselines. To avoid unfair numerical comparisons across different task definitions and experimental settings, we provide a high-level comparison of reported capabilities and performance.

The high-level comparison is presented in Table~\ref{table:exp baselines}, where we focus on whether each method supports diverse striking skills, precise landing point control, and real-world human–robot rallies. Our method supports all three aspects.

\begin{table}
\caption{High-level comparison with existing methods.}
\label{table:exp baselines}
\begin{center}
\begin{tabular}{cccc}
\hline
Method & \makecell{Diverse\\skills} & \makecell{Landing point\\control} & \makecell{Human-robot\\rallies}\\
\hline
\textbf{ours} & \yesmark & \yesmark & \yesmark\\
\hline
annealed curriculum \cite{liu2025humanoid} & \nomark & \nomark & \yesmark\\
\hline
Imitation-to-Interaction \cite{chen2026learning} & \yesmark & \nomark & \nomark\\
\hline
legged manipulators \cite{scirobotics.adu3922} & \nomark & \nomark & \yesmark\\
\hline
\end{tabular}
\end{center}
\end{table}

\paragraph{Quantitative evaluations of our method}
We design two experiments for quantitative evaluations, return evaluation and rally evaluation. In return evaluation, a robot attempts to return shuttles with randomly sampled incoming trajectories from the ones generated during training, and we define 10 returns as 1 episode. The target region is randomly sampled for each return, and the shuttlecocks are launched at intervals of $1.5\text{--}2.5\,\mathrm{s}$. In rally evaluation, two robots rally with each other using the same policy, and we define 1 rally attempt as 1 episode, with a maximum duration of $1\,\mathrm{min}$. The target return region is fixed to $\mathcal{T}_5$ for both. We run 300 parallel environments in Isaac Gym, with each environment completing 10 episodes for both experiments.

For return evaluation, we quantify the performance using the following metrics:
\begin{itemize}
    \item \textbf{Valid Strike Rate (VSR)} is the percentage of trials satisfying Eq.~\eqref{eq:H-SR};
    \item \textbf{Return Success Rate (RSR)} is the percentage of trials satisfying Eq.~\eqref{eq:H-SR} and $d_{\mathrm{out}}=0$;
    \item \textbf{Impact Position Error (IPE)} is the mean distance between the racket center and the target striking position at the desired striking time;
    \item \textbf{Landing Error (LE)} is the mean distance between the resulting landing position and the center of the target return region over valid strikes;
    \item \textbf{Smoothness (Smooth.)} is the mean absolute joint acceleration over all joints and control time steps;
    \item \textbf{Torque (Tor.)} is the mean absolute joint torque over all joints and control time steps.
\end{itemize}
For rally evaluation, we additionally introduce \textbf{Hits per Rally (HpR)}, defined as the average number of successful hits in each rally.

The experimental results are summarized in Table~\ref{table:exp stats}. Beyond the overall performance, we also report the average performance of each skill. The right forehand and left backhand skills can achieve VSRs over 92.0\% and RSRs of approximately 85.0\%, whereas the overhead skill achieves lower rates of 75.2\% and 68.5\% respectively. This degradation is associated with the substantially larger workspace of the overhead skill, particularly in the rear-court region, because aggressive backward locomotion relies heavily on sole contact with the ground, increasing the risk of falling and thus limiting the maximum backward speed learned by the policy. Consistently, we observe in simulation that the policy chooses to stay at the origin rather than attempting to reach shuttles too far behind. This also explains the relatively larger IPE of the overhead skill. However for valid strikes, the overhead skill achieves the lowest LE of $0.444\mathrm{m}$. Overall, our method achieves a VSR of 88.9\% and an RSR of 81.5\%. This performance is comparable to the baselines, while covering much larger workspaces, approximately $8.5\times$ that in \cite{liu2025humanoid} and $4.0\times$ that in Imitation-to-Interaction \cite{chen2026learning}. Importantly, the enlarged workspace does not substantially increase the regularization metrics. Furthermore, our method achieves an HpR of approximately 53, providing an integrated evaluation of its striking reliability and landing point control ability. These results show that our method outperforms recent representative methods by a substantial margin.

\begin{table*}
\caption{Experimental results (All rows except the last are from simulation).}
\label{table:exp stats}
\begin{center}
\begin{tabular}{lccccccc}
\hline
\multicolumn{1}{c}{Setting} &
VSR(\%) $\uparrow$ & RSR(\%) $\uparrow$ & IPE($\mathrm{m}$) $\downarrow$ & LE($\mathrm{m}$) $\downarrow$ & Smooth.($\mathrm{rad/s^2}$) $\downarrow$ & Tor.($\mathrm{N \cdot m}$) $\downarrow$ & HpR $\uparrow$\\
\cmidrule(r){1-7}
\cmidrule(l){8-8}
\rowcolor{gray!15}
\textbf{ours full} & 88.9$\pm$3.2 & \textbf{81.5$\pm$3.8} & 0.319$\pm$0.077 & \textbf{0.450$\pm$0.030} & \textbf{10.723$\pm$0.518} & \textbf{5.419$\pm$0.110} & \textbf{52.718$\pm$4.371}\\
\rowcolor{gray!15}
\hspace{1em} - right forehand & 92.1 & 84.8 & 0.228 & 0.450 & 11.523 & 5.576 & --\\
\rowcolor{gray!15}
\hspace{1em} - left backhand & 92.9 & 85.1 & 0.266 & 0.452 & 9.143 & 5.139 & --\\
\rowcolor{gray!15}
\hspace{1em} - overhead & 75.2 & 68.5 & 0.582 & 0.444 & 12.773 & 5.755 & --\\
\cmidrule(r){1-7}
\cmidrule(l){8-8}
w/o multi-AMP & 87.8$\pm$3.2 & 77.6$\pm$4.1 & 0.170$\pm$0.038 & 0.480$\pm$0.038 & 14.369$\pm$0.848 & 5.978$\pm$0.148 & 45.168$\pm$6.017\\
\rowcolor{gray!15}
w/o learned selector & 82.0$\pm$4.0 & 74.0$\pm$4.6 & 0.402$\pm$0.086 & 0.462$\pm$0.034 & 11.627$\pm$0.711 & 5.573$\pm$0.137 & 19.033$\pm$5.090\\
\rowcolor{gray!15}
\hspace{1em} - right forehand & 87.2 & 78.7 & 0.333 & 0.461 & 10.849 & 5.474 & --\\
\rowcolor{gray!15}
\hspace{1em} - left backhand & 84.1 & 75.6 & 0.492 & 0.469 & 9.053 & 5.118 & --\\
\rowcolor{gray!15}
\hspace{1em} - overhead & 74.5 & 67.6 & 0.382 & 0.455 & 15.077 & 6.143 & --\\
w/o return objective & \textbf{97.7$\pm$1.5} & 19.1$\pm$3.7 & \textbf{0.091$\pm$0.008} & 1.683$\pm$0.096 & 10.971$\pm$0.620 & 5.622$\pm$0.115 & 4.210$\pm$1.322\\
\rowcolor{gray!15}
PPO \cite{schulman2017proximal} & 26.2$\pm$4.7 & 8.3$\pm$2.7 & 0.655$\pm$0.041 & 1.171$\pm$0.121 & 19.447$\pm$0.780 & 5.653$\pm$0.143 & 6.572$\pm$4.919\\
\cmidrule(r){1-7}
\cmidrule(l){8-8}
real-robot & 81.0 & 25.5 & 0.148 & 1.218 & 6.329 & 5.260 & 11.772\\
\hline
\end{tabular}
\end{center}
\end{table*}

\begin{figure*}
  \vspace*{-0.5\baselineskip}
  \centering
  \includegraphics[width=0.9\textwidth]{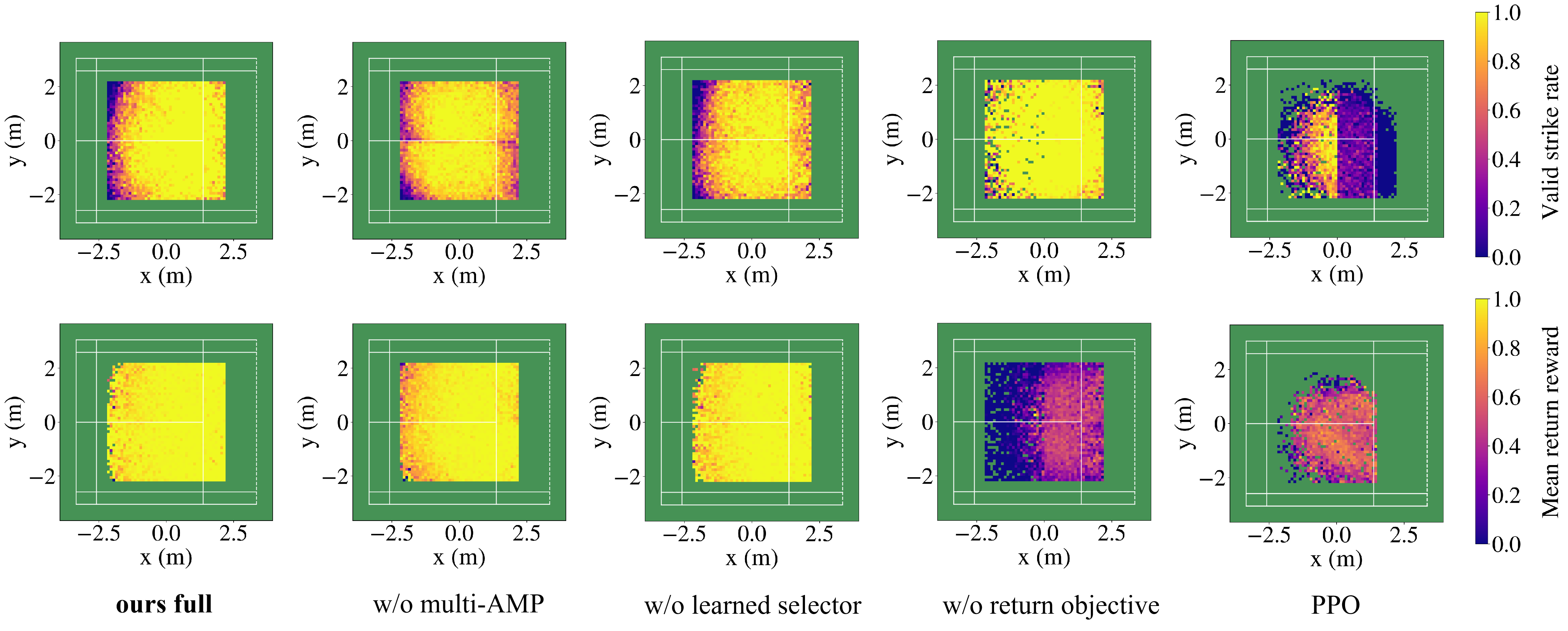} 
  \caption{\textbf{Visualization of valid strike rate and return reward.} The top row shows the valid strike rate at different target striking positions, while the bottom row shows the mean return reward conditioned on valid strikes at different target striking positions. The five columns, from left to right, correspond to settings ours full, w/o multi-AMP, w/o learnable selector, w/o return objective, and PPO respectively.}
  \label{fig:exp basic heatmap}
\end{figure*}

To further illustrate the workspace coverage and landing point control ability, we visualize the VSR and the return reward defined in Eq.~\eqref{eq:return_reward} at different target striking positions in Fig.~\ref{fig:exp basic heatmap}. Consistent with the previous analysis, the VSR heatmaps show that VSRs mainly degrade near the front and rear boundaries of the workspace, where the robot needs to reach more distant positions within a limited time, particularly at the rear boundary. However, the return reward heatmaps show that the policy generally maintains accurate landing point control for valid strikes across the workspaces.

\subsection{Ablation Studies on Main Contributions}

\paragraph{Ablation on multi-AMP}
To evaluate the effect of multi-AMP guidance, we combine all references of three skills into one dataset and use a unified discriminator. Since this setting no longer differentiates between skills, we evaluate both high and low striking positions for each incoming trajectory and select the one with higher utility for computing evaluation metrics, as an alternative to the skill selector.

Although achieving a lower IPE, the single-AMP variant obtains a decreased RSR of 77.6\%, compared with 81.5\% for the full method, and LE increases from $0.450\,\mathrm{m}$ to $0.480\,\mathrm{m}$. Regularization metrics and HpR also degrade. These results support the benefit of maintaining an explicit repertoire of striking skills in our formulation.

\paragraph{Ablation on skill selector}
To evaluate the effect of the learned skill selector, we compare against a variant that uses a geometry-based selector instead, which chooses a high or low target striking position with equal probability and then selects the skill based on the striking position.

Without the learned skill selector, both VSR and RSR decrease substantially, consequently leading to a lower HpR. This performance degradation indicates that the learned skill selector improves overall return performance, by exploiting the complementary capabilities of the skills. As shown in Fig.~\ref{fig:exp basic heatmap}, using the selector particularly improves the VSR near the front boundary and the return reward near the rear boundary. This complementary use of the skills also explains the shift in per-skill metrics. In the full method, both underhand skills achieve better return performance, while the overhead skill exhibits a higher IPE as the selection process increases its portion of challenging backcourt returns. Nevertheless, the overall performance improves.



\begin{figure}
  \centering
  \includegraphics[width=0.44\textwidth]{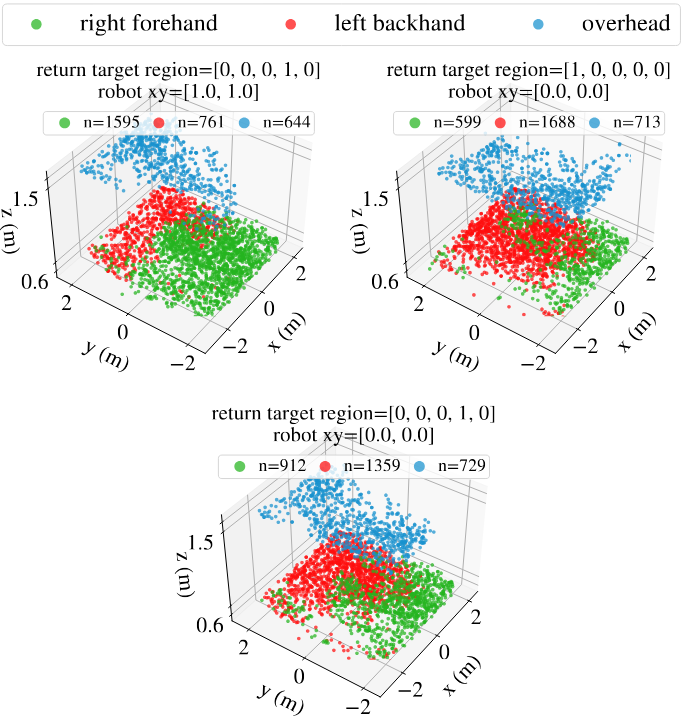}
  \caption{\textbf{Visualization of the learned skill selector for different robot-base $xy$-position and desired return regions.} Selections for the right forehand, left backhand, and overhead skills are shown in green, red, and blue respectively. The top-left panel indicates robot-base $xy$-position $(1,1)\,\mathrm{m}$ for return region $\mathcal{T}_4$, the top-right panel indicates robot-base $xy$-position $(0,0)\,\mathrm{m}$ for return region $\mathcal{T}_1$, and the bottom panel indicates robot-base $xy$-position $(0,0)\,\mathrm{m}$ for return region $\mathcal{T}_4$.}
  \label{fig:exp selector}
\end{figure}

We further illustrate the learned skill selector's dependence on the robot position and the desired return region in Fig.~\ref{fig:exp selector}. We first compare the top-left and bottom panels, which use the same return region but different robot-base positions. As the robot base shifts in the positive $x$- and $y$-directions (left-front), the right forehand skill is selected more frequently. This is because the right forehand skill becomes more suitable after the base shift. This demonstrates that the task utility varies with the robot position. We then compare the top-right and bottom panels, which use the same robot-base position but different return regions. When the return region changes from $\mathcal{T}_1$ to $\mathcal{T}_4$, many target striking positions previously assigned to the left backhand skill are instead assigned to the right forehand skill. To examine this shift, we compare the performance of two underhand skills. For $\mathcal{T}_1$, the right forehand and left backhand achieve RSRs of 88.0\% and 91.4\%, with LEs of 0.412~m and 0.401~m, respectively. For $\mathcal{T}_4$, their RSRs are 77.3\% and 75.6\%, with LEs of 0.520~m and 0.529~m, respectively. The observed shift in skill selection, together with the reversal in the better-performing underhand skill across two return regions, illustrates that the task utility also depends on the return region. These comparisons support the effectiveness of including robot position and return region as inputs when selecting skills.

\paragraph{Ablation on landing point control}
We further investigate the contribution of the return reward by introducing a variant without using it. The learned skill selector is disabled as there is no return objective to guide the selection.

\begin{figure}
  \centering
  \includegraphics[width=0.49\textwidth]{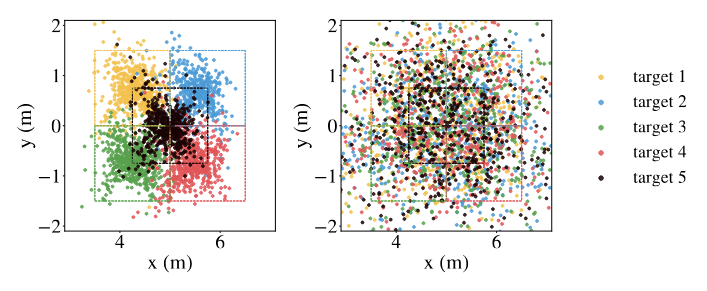}
  \caption{\textbf{Visualization of landing point distributions.} The left and right panels are the landing point distributions with and without the return reward respectively. The landing point positions corresponding to target return regions $\mathcal{T}_1$ to $\mathcal{T}_5$ are shown as yellow, blue, green, red, and black dots respectively. Each region's center is marked by a plus sign, and its boundary by dashed lines, both in the corresponding color.}
  \label{fig:exp landing point}
\end{figure}

Despite the improved striking accuracy, removing the return reward substantially degrades landing point control. As a more intuitive comparison, we visualize the landing point distributions with and without the return reward in Fig.~\ref{fig:exp landing point}. Removing the return reward results in a notably more dispersed landing point distribution.

\paragraph{Comparison with PPO-only} Since two baselines use PPO without reference motions \cite{scirobotics.adu3922, liu2025humanoid}, we also include this setting for comparison. However, both striking and return performance are unsatisfactory, with valid strikes only near the origin. This may be because large workspace and sparse striking reward make it difficult to discover effective locomotion and striking behaviors without careful tuning.

\subsection{Validation on the Real Robot}
The real-world experiments consist of two parts: evaluation of landing point control and human–robot rallies. For the landing point evaluation, we test all five target return regions with around 40 shuttles for each region. In addition to the metrics in Table~\ref{table:exp stats}, we report the mean outgoing shuttle speed, and mean landing $xy-$position corresponding to each target region in Table~\ref{table:exp real world stats}.

\begin{table}
\caption{Real-world return results across different target regions.}
\label{table:exp real world stats}
\begin{center}
\begin{tabular}{cccc}
\hline
\makecell{Target\\region} & \makecell{Outgoing shuttle\\speed ($\mathrm{m/s}$)} & \makecell{Landing\\$x$-position ($\mathrm{m}$)} & \makecell{Landing\\$y$-position ($\mathrm{m}$)}\\
\hline
$\mathcal{T}_1$ & 7.433$\pm$1.398 & 3.574$\pm$1.153 & -0.780$\pm$0.544\\
$\mathcal{T}_2$ & 10.964$\pm$2.140 & 5.533$\pm$1.351 & -0.051$\pm$0.644\\
$\mathcal{T}_3$ & 7.597$\pm$1.902 & 3.902$\pm$1.200 & -0.834$\pm$0.404\\
$\mathcal{T}_4$ & 11.637$\pm$1.546 & 5.926$\pm$0.698 & -0.869$\pm$0.572\\
$\mathcal{T}_5$ & 8.912$\pm$1.661 & 4.705$\pm$0.919 & -0.747$\pm$0.446\\
\hline
\end{tabular}
\end{center}
\end{table}

On the real robot, the policy maintains high striking accuracy while landing point control shows reduced precision compared with simulation. We further examine the region-wise results in Table~\ref{table:exp real world stats}. When the target $x$-position increases, both the outgoing shuttle speed and the landing $x$-position increase accordingly. However, the policy exhibits weaker control along $y$-axis, with especially larger deviations for $\mathcal{T}_1$ and $\mathcal{T}_2$. We attribute these deviations mainly to two sources of the sim-to-real gap. First, we use simplified racket–shuttle collision and shuttle aerodynamic parameters vary across real shuttlecocks. Second, the skill selector is trained using simulation results and must select a skill based on early-stage trajectory predictions that are not yet sufficiently accurate during real-world deployment.

\begin{figure}
  \centering
  \includegraphics[width=0.45\textwidth]{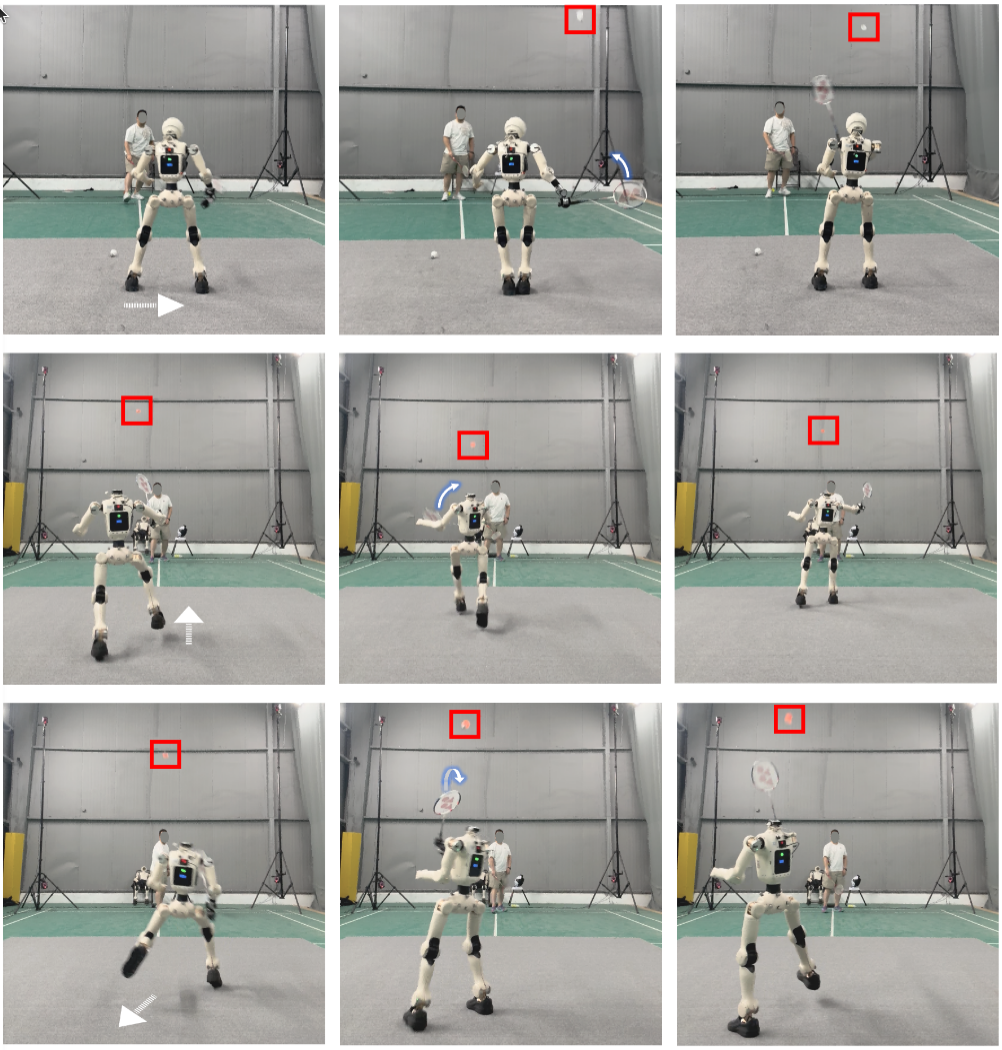}
  \caption{\textbf{Real-world snapshots.} Sequences of representative real-world badminton motions. Time progresses from left to right within each row.}
  \label{fig:exp real world snapshots}
\end{figure}

Human-robot rallies are conducted with the target return region fixed to $\mathcal{T}_5$ to facilitate returns by the human player. The robot sustained rallies exceeding 40 hits with each of three different human partners, with an average rally length of 11 hits. In comparison, method in \cite{liu2025humanoid} sustained only a few hits, while legged manipulators in \cite{scirobotics.adu3922} sustained up to 10 hits. In addition, we occasionally returned the shuttle to locations far from the robot to test its locomotion capability. The robot successfully returned these challenging hits, reaching estimated peak horizontal base acceleration of $14.556\,\mathrm{m/s^2}$ and speed of $3.010\,\mathrm{m/s}$ respectively. Several snapshots are presented in Fig.~\ref{fig:exp real world snapshots} to illustrate the locomotion capability.


\section{Conclusion and Future Work}

In this paper, we introduce \textit{Beyond Hitting}, a learning framework that enables diverse stroke behaviors and controllable return placement for humanoid badminton. Through multi-AMP style priors, task-conditioned skill selector, and targeted return control, the proposed system learns complementary stroke skills, expands the functional interception workspace, and achieves the longest human--humanoid badminton rallies demonstrated to date. These results highlight the potential of the proposed learning framework to generalize across racket sports and broader multi-skill athletic tasks.

Despite strong simulation and real-world performance, several limitations remain. The current system still relies on motion capture for robot and shuttle localization, restricting deployment to controlled environments. Future work will replace external tracking with onboard vision for fully self-contained perception and control. The interception workspace remains smaller than a standard singles badminton court. Further expanding whole-body mobility and court coverage will be necessary for more complete on-court play. The learned repertoire also lacks advanced badminton skills such as lunges and smashes, and the demonstrated rallies remain closer to recreational exchanges than competitive play. Future work will extend the repertoire and introduce multi agent adversarial reinforcement learning to explore point-scoring strategies rather than rally continuation alone.


\bibliographystyle{IEEEtran}
\bibliography{main}

\end{document}